\documentclass[10pt,twocolumn,letterpaper]{article}

\usepackage{cvpr}
\usepackage{graphicx}
\usepackage{amsmath}
\usepackage{amssymb}
\usepackage{booktabs}
\usepackage{multirow}
\usepackage{algorithm}
\usepackage{algpseudocode}
\usepackage[numbers,sort&compress,square,comma]{natbib}
\usepackage[pagebackref=false,breaklinks=true,colorlinks,allcolors=cvprblue]{hyperref}

\DeclareMathOperator{\Resize}{Resize}
\DeclareMathOperator{\Mean}{Mean}
\DeclareMathOperator{\softmax}{softmax}
\DeclareMathOperator{\Pool}{Pool}
\DeclareMathOperator{\sigmoid}{sigmoid}
\DeclareMathOperator{\diag}{diag}
\DeclareMathOperator{\Concat}{Concat}
\DeclareMathOperator{\RepeatOp}{Repeat}
\DeclareMathOperator{\ZeroConv}{ZeroConv}
\newcommand{\Lo}{\mathcal{L}}

\algrenewcommand\algorithmicrequire{\textbf{Input:}}
\algrenewcommand\algorithmicensure{\textbf{Output:}}
\algrenewcommand\alglinenumber[1]{\footnotesize #1:}

\title{Let It Beat with EchoCVDiff: Cross-View Generation of Full-Cycle\\
Echocardiographic Videos from an Arbitrary Frame}

\author{
Ruoyu Wang \qquad Wenqi Ren \qquad Yuning Cui \qquad Xiaorui Luo\\
Xintong Liu \qquad Shirui Luo \qquad Linchao Zhang
}
\hypersetup{pdfauthor={Ruoyu Wang, Wenqi Ren, Yuning Cui, Xiaorui Luo, Xintong Liu, Shirui Luo, Linchao Zhang}}

\begin{document}
\maketitle

\begin{abstract}
Echocardiography captures complex, nonlinear cardiac motion, and acquiring and registering images from complementary views is costly and difficult. Generating a physiologically plausible video in another view from a single frame requires inferring both the target anatomy and its motion throughout the cardiac cycle. Existing cross-view generation methods typically rely on a video from the source view, whereas methods that synthesize a cardiac cycle from a single frame generally operate within the same view. We introduce \textbf{\textit{EchoCVDiff}}, which unifies cross-view structure inference and full-cycle video synthesis. To our knowledge, EchoCVDiff is the first framework to generate a complete cardiac cycle in the apical two-chamber (A2C) view from a single apical four-chamber (A4C) frame acquired at an arbitrary phase. EchoCVDiff uses the estimated phase of the input frame to infer an end-diastolic left ventricular contour in the target view and samples a continuous sequence of contours over the cardiac cycle. The framewise contours and source image features then guide video diffusion, providing explicit control over ventricular geometry and motion during synthesis. Experiments on EchoXFlow and CAMUS show that EchoCVDiff outperforms leading baselines in video quality and produces left ventricular contours that closely match the reference contours. The source code and pretrained models will be publicly released upon acceptance.
\end{abstract}

\begin{figure*}[t]
  \centering
  \includegraphics[width=\textwidth]{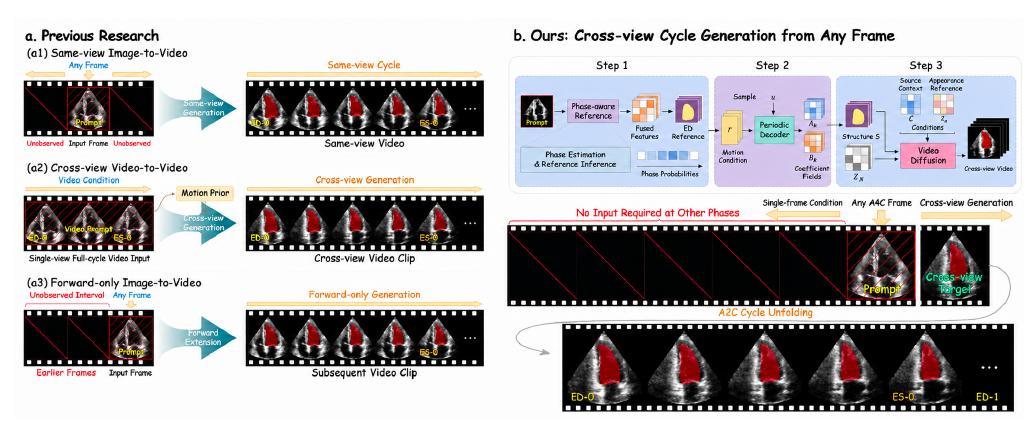}
  \caption{\textbf{Comparison between our task and existing generation settings.} (a1) Single-frame-driven same-view generation. (a2) Cross-view generation conditioned on a source video. (a3) Forward-only single-frame video generation along time. (b) EchoCVDiff infers the target reference structure from one source image at an arbitrary phase, generates continuous cycle contours, and synthesizes the cross-view video accordingly. ED-1 denotes the next end-diastole.}
  \label{fig:task}
\end{figure*}

\section{Introduction}
\label{sec:intro}

Echocardiography (Echo) uses ultrasound to visualize the structure and motion of the heart in real time and is a key imaging modality for assessing cardiac function. In recent years, deep learning has made remarkable progress in cardiac chamber segmentation and cardiac function analysis~\cite{leclerc2019camus,ouyang2020video,reddy2023video}, advancing the automation of echo interpretation. Reliable analysis, however, still depends on clear and sufficient image observations. In practice, differences in operator experience and acquisition conditions often make image quality, viewing angle, and cardiac-cycle coverage inconsistent, which limits the use of automated analysis methods across examination conditions.

In clinical examinations, the apical four-chamber (A4C) and apical two-chamber (A2C) views depict the same heart from different planes, and clinicians usually combine their complementary information to assess cardiac function. Compared with A4C, however, A2C is harder for inexperienced operators to acquire, so this view may be missing from an examination~\cite{kondori2025controlechosynth}. Advances of generative models in modeling echo morphology and motion~\cite{chen2024ultrasound,reynaud2024echonet,zhou2024heartbeat} open up new possibilities for completing missing views. Prior work has attempted to synthesize A2C images from A4C videos~\cite{kondori2025controlechosynth}, but such methods still need to extract continuous motion cues from the source sequence and cannot be directly applied when only a single image is available.

Echo videos must also present continuous, ordered periodic motion. One complete contraction and relaxation constitutes a cardiac cycle, the different stages of which are referred to as cardiac phases; the coherent morphological changes across them underpin the physiological plausibility of a generated video. Prior work can generate a complete cycle in the same view from an arbitrary single frame~\cite{zhang2026echovdiff}, but the input image still directly shows the structure of the target plane. Cross-view single-frame generation, in contrast, has to infer the unseen target morphology and the complete motion simultaneously, while coping with the varying stage at which the input frame is captured. As shown in Fig.~\ref{fig:task}, the limitations of existing methods in input conditions and generation scope lead to our central question:

\begin{center}
\fbox{\parbox{0.9\linewidth}{\centering\textbf{Can a complete cardiac-cycle video be generated across views from a single frame at an arbitrary phase?}}}
\end{center}

Generating a coherent cardiac cycle across views requires learning cross-view chamber morphology while accounting for the input phase. We propose \textbf{EchoCVDiff} (\textbf{C}ross \textbf{V}iew \textbf{Diff}usion for \textbf{Echo}cardiographic Video Generation), a phase-aware framework that generates a complete A2C cycle from a single A4C frame at an arbitrary phase. Its three stages connect structure inference, motion modeling, and video synthesis. First, a multi-task strategy uses paired views of the same patient to jointly estimate the input phase and predict the left-ventricle (\textbf{LV}) reference contour at A2C end-diastole. Next, a reference-contour-guided stochastic motion model learns contraction and relaxation from A2C videos. One motion sample produces continuous contours from end-diastole (ED), through end-systole (ES), toward the next ED. Finally, per-frame contours and source-image features jointly guide video diffusion. We evaluate full-cycle generation on EchoXFlow and external image quality and chamber morphology on CAMUS, validating each stage.

Our main contributions are summarized as follows.
\begin{itemize}
  \setlength{\itemsep}{0pt}\setlength{\parskip}{0pt}
  \item We are the first to bring cross-view structure inference and full-cycle generation into a unified framework, \textbf{EchoCVDiff}, which takes only one A4C image at an arbitrary phase as the conditioning input and generates a complete cardiac-cycle video in the A2C view.
  \item We design a \textbf{phase-aware cross-view multi-task learning strategy} that jointly learns input-phase estimation and target-structure prediction, providing a unified end-diastolic reference contour for A2C full-cycle generation.
  \item We develop \textbf{structure-guided stochastic cycle generation} and \textbf{video diffusion}, in which continuous chamber contours bridge motion modeling and image synthesis, and achieve better generation performance than the compared methods on EchoXFlow and CAMUS.
\end{itemize}

\begin{figure*}[t]
  \centering
  \includegraphics[width=\textwidth]{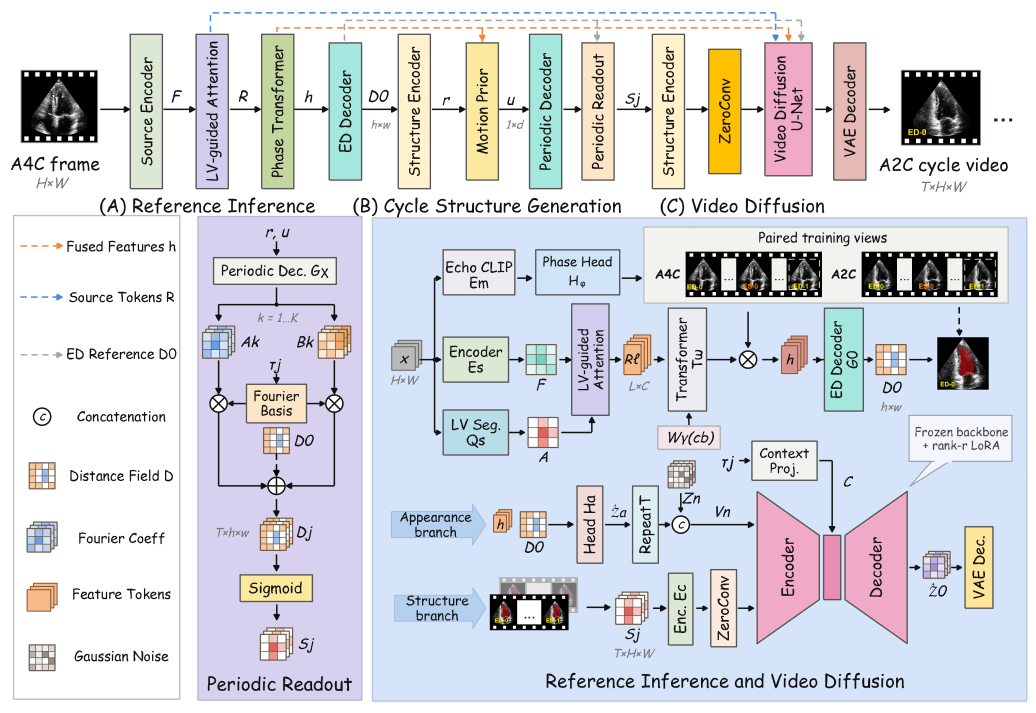}
  \caption{\textbf{Overview of EchoCVDiff.} Top: the single-frame cross-view cycle generation pipeline. Bottom: module details. Orange, blue, and gray dashed lines denote the fused feature, the source tokens, and the ED reference, respectively. The paired two-view sequences are used only for training, and inference takes a single A4C frame as input; ED-1 is the boundary of the next cycle.}
  \label{fig:overview}
\end{figure*}

\section{Related Work}
\label{sec:related}

\subsection{Echo Image-to-Video Generation}
Echo synthesis must reproduce tissue motion, speckle, and imaging artifacts. Latent and video diffusion~\cite{blattmann2023align,guo2024animatediff,ho2022video,rombach2022high} support image-to-video synthesis~\cite{ren2024consisti2v,xing2024dynamicrafter,yang2025cogvideox,zhang2025framepack}. ControlNet~\cite{zhang2023adding} and SparseCtrl~\cite{guo2024sparsectrl} add structural and sparse temporal conditions, while video segmentation~\cite{ravi2025sam2} supplies contours. Ultrasound methods condition generation on source images~\cite{chen2024ultrasound}, local/global cues~\cite{zhou2024heartbeat}, or electrocardiograms~\cite{li2025echopulse}, transfer motion with content--texture decoupling~\cite{zhou2026onuvs}, and use one-step latent flow matching~\cite{oladokun2026echolvfm}. EchoNet-Synthetic~\cite{reynaud2024echonet} and EchoFID~\cite{wu2026echofid} evaluate downstream utility and domain-specific image quality, respectively.

\subsection{Single-Frame-to-Cycle Generation}
Single-frame generation must infer motion beyond the observed morphology. Existing methods use explicit motion~\cite{shi2024motioni2v}, masks~\cite{yariv2025through}, trajectories and local conditions~\cite{geng2025motion,zhang2025motionpro,zhang2026flextraj}, motion-intensity control~\cite{shi2025motionstone}, or inference-time guidance~\cite{choi2026alg,tian2025extrapolating}. Cardiac-cycle synthesis additionally requires phase alignment: latent motion profiling~\cite{yang2025latent} localizes cardiac stages, and EchoVDiff~\cite{zhang2026echovdiff} generates a complete same-view cycle from an arbitrary-phase frame. Its input already depicts the target plane.

\subsection{Cross-View Generation}
EchoCLIP~\cite{christensen2024echoclip} learns image--report representations; echo foundation models~\cite{kim2025echofm,yang2025echocardmae,zhang2026echovisionfm} encode transferable anatomy and motion, while EchoPrime~\cite{vukadinovic2026echoprime} integrates complementary clips by view. ControlEchoSynth~\cite{kondori2025controlechosynth} generates A2C sequences from A4C videos using frame-difference motion masks. Our setting therefore requires phase-aware target-reference inference and full-cycle motion generation.

\section{Method}
\label{sec:method}

\noindent\textbf{Problem and cycle definition.}
Given an A4C image $x\in[0,1]^{H\times W}$ at an arbitrary cardiac phase, we generate a complete A2C cardiac-cycle video $\widehat{Y}=\{\widehat{Y}_j\}_{j=0}^{T-1}$ of the same patient, inferring both the unobserved target anatomy and its continuous motion. The target video starts at ED and is uniformly sampled at $\tau_j=j/T$, covering contraction and relaxation without repeating ED. The two-view heartbeats used for training are acquired independently, so the source input phase and the target cycle time are defined separately; inference reads only one A4C image.

\noindent\textbf{Overall framework.}
As shown in Fig.~\ref{fig:overview}, stage A jointly estimates the input phase and the A2C ED reference contour while retaining a subject-specific representation (Sec.~\ref{sec:ref}); stage B samples one motion variable per cycle to generate continuous contours (Sec.~\ref{sec:cycle}); and stage C injects the per-frame contours, the source context, and a predicted appearance reference into video diffusion (Sec.~\ref{sec:video}).

\subsection{Phase-Aware Reference Inference}
\label{sec:ref}
Chamber size reflects both individual anatomy and the input phase: a small systolic chamber does not imply a small ED shape. Stage A therefore learns the input phase and the target ED contour jointly, mapping different source phases to a unified reference.

\noindent\textbf{Source image encoding.}
A trainable encoder $E_s$ extracts $F=E_s(2x-1)$, and a frozen A4C segmentation network $Q_s$ gives an aligned chamber probability map $A=\Resize(Q_s(x))$; $F_p$ and $A_p$ are their values at position $p$. A frozen EchoCLIP~\cite{christensen2024echoclip} encoder provides the medical feature $e_m=E_m(P_m(x))$, where the preprocessing $P_m$ replicates the grayscale image to three channels.

\noindent\textbf{LV-guided pooling.}
$F_p$ is projected to keys $k_p$ and values $v_p$ and attended by $L$ queries $q_\ell$: $\log(A_p+\varepsilon)$ is added to the dot product scaled by $\sqrt{d}$ and normalized over space to give $a_{\ell p}$ ($d$: key dimension; $\varepsilon$: stabilizer). The regional tokens $R_\ell=\sum_p a_{\ell p}v_p$ and the global token $R_g=\Mean_p F_p+W_m e_m$, with $W_m$ a dimension-aligning projection, are concatenated into the source representation $R$.

\noindent\textbf{Phase-probability fusion.}
Similar shapes occur in both systole and diastole, which a hard phase decision ignores. A phase head predicts the probabilities of $P$ bins over the unit cycle $[0,1)$, $\pi=\softmax(H_\phi(R_g))$, and a shared phase-aware Transformer $\mathcal{T}_\omega$ processes $R$ under each phase hypothesis. With $c_b$ the center of bin $b$, the reference feature is
\begin{equation}
  h=\sum_b \pi_b \Pool\bigl[\mathcal{T}_\omega\bigl(R+W\gamma(c_b)\bigr)\bigr],
  \label{eq:fusion}
\end{equation}
where $\gamma(t)=[\sin(2\pi kt),\cos(2\pi kt)]_{k=1}^{4}$ is a circular encoding, $W$ a linear projection, and $\Pool$ token averaging; all branches share parameters.

\noindent\textbf{Phase supervision.}
The target $\phi$ is the normalized position of the input frame between the two adjacent ED boundaries of the source heartbeat. With $d_{\mathrm{circ}}(a,b)=\min(|a-b|,1-|a-b|)$, we build soft labels $\pi_b^*\propto\exp[-d_{\mathrm{circ}}(\phi,c_b)^2/(2\sigma_\phi^2)]$ normalized over bins, so that phases adjacent across the wrap-around near ED receive continuous supervision. The phase loss $\Lo_\phi$ is the cross-entropy to the soft labels, averaged over the batch with the confidence weights $w_{\phi,i}$ of the cycle-boundary annotations.

\noindent\textbf{ED reference decoding.}
The ED decoder in Fig.~\ref{fig:overview}A predicts the LV contour distance field $D_0=d_{\max}\tanh(G_0(h))$, bounded by $d_{\max}$: negative inside the chamber, positive outside, with the zero level set as the predicted contour. The soft chamber region is $S_0=\sigmoid(-D_0/\delta)$, with $\delta$ the boundary transition width.

\noindent\textbf{Reference structure supervision.}
From the target ED mask $M_0^*$ we build a normalized, truncated distance field $D_0^*$. With the region error $\mathcal{D}$ the sum of the Dice loss and the pixel-averaged binary cross-entropy, the reference loss is
\begin{equation}
  \Lo_{\mathrm{ref}}=\tfrac{1}{B}\textstyle\sum_i r_{i0}\bigl[\mathcal{D}(S_{i0},M_{i0}^*)+\lambda_d\Mean|D_{i0}-D_{i0}^*|\bigr],
  \label{eq:ref}
\end{equation}
where $B$ is the batch size, $r_{i0}$ the confidence weight of the $i$-th ED contour, and $\lambda_d$ the weight of the structure-field error. Contours come from manual annotations or an auxiliary segmentation network; missing ones get zero weight. The bracketed term, the geometric error $\ell_g$, is reused to supervise the cycle structure.

\noindent\textbf{Cross-phase consistency.}
Two frames from the same source heartbeat are read separately by the shared branch, and a consistent ED reference is enforced with $\Lo_{\mathrm{inv}}=\Mean|D_0^{(a)}-D_0^{(b)}|$, which needs no pixel-wise correspondence. $D_0$ and $h$ form the motion condition, while $R$ provides subject-specific context.

\subsection{Stochastic Cycle Structure Generation}
\label{sec:cycle}

\begin{figure}[t]
  \centering
  \includegraphics[width=\linewidth]{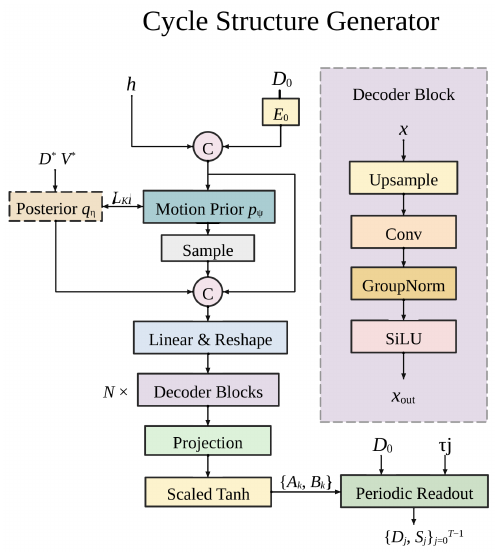}
  \caption{\textbf{Stochastic cycle structure generation.} The conditional prior samples the motion variable at inference, and the posterior is used only for training; the periodic readout outputs the structure-field and soft-chamber sequences.}
  \label{fig:cycle}
\end{figure}

\begin{algorithm}[t]
\caption{Reference-conditioned stochastic cycle structure generation}
\label{alg:cycle}
\small
\begin{algorithmic}[1]
\Require ED reference field $D_0$, fused feature $h$,\par
  \hspace*{1.5em}target time grid $\{\tau_j\}_{j=0}^{T-1}$
\Ensure Structure-field sequence $D$; soft-chamber sequence $S$
\State $r\gets[h,E_0(D_0)]$
\State Compute $\mu_p,\sigma_p$ from $p_\psi(u\mid r)$
\State $\xi\sim\mathcal{N}(0,I)$
\State $u\gets\mu_p+\sigma_p\odot\xi$ \Comment{sampled once per cycle}
\State $\{(A_k,B_k)\}_{k=1}^{K}\gets a_{\max}\tanh(G_\chi(r,u))$
\For{$j=0,\dots,T-1$}
  \State $D_j\gets D_0$
  \For{$k=1,\dots,K$}
    \State $D_j\gets D_j+A_k[\cos(2\pi k\tau_j)-1]$\par
      \hspace*{5.2em}$+\,B_k\sin(2\pi k\tau_j)$
  \EndFor
  \State $S_j\gets\sigmoid(-D_j/\delta)$
\EndFor
\State \Return $D,S$
\end{algorithmic}
\end{algorithm}

A single frame cannot uniquely determine the target motion. Stage B (Fig.~\ref{fig:cycle}) samples one motion variable per cycle and queries the contour at each time through a continuous periodic function.

\noindent\textbf{Conditional motion distribution.}
The structure encoder $E_0$ in Fig.~\ref{fig:overview}B compresses the ED structure field into a geometry vector, giving the motion condition $r=[h,E_0(D_0)]$. A prior network estimates $\mu_p$ and $\sigma_p$ of a diagonal Gaussian over cycle motions, $p_\psi(u\mid r)=\mathcal{N}(\mu_p,\diag(\sigma_p^2))$. During training, a posterior network reads $r$, the target structure-field sequence $D^*$, and its validity flags $V^*$, which separate missing contours from genuinely small chambers, to give $q_\eta(u\mid r,D^*,V^*)$. A reparameterized sample $u_q$ reconstructs the target structure, and the KL divergence $\Lo_{\mathrm{KL}}$ fits the prior to the posterior; inference samples from the prior only.

\noindent\textbf{Continuous periodic decoding.}
Given $r$ and a motion sample $u$, the motion decoder in Fig.~\ref{fig:overview}B predicts $K$ pairs of 2D coefficient fields in one pass, $(A_k,B_k)=a_{\max}\tanh(G_\chi(r,u))_k$, bounded by $a_{\max}$ and shared over the cycle. The structure at time $\tau$ is
\begin{equation}
  D(\tau)=D_0+\textstyle\sum_{k=1}^{K}\bigl\{A_k[\cos(2\pi k\tau)-1]+B_k\sin(2\pi k\tau)\bigr\}.
  \label{eq:periodic}
\end{equation}
Subtracting $1$ from the cosine makes the residual vanish at ED, while the sine and higher-order terms let contraction and relaxation proceed at different rates. As $D(0)=D(1)=D_0$ and $D'(0)=D'(1)$, the shape and its rate of change are continuous at the wrap-around. Querying $D_j=D(\tau_j)$ and $S_j=\sigmoid(-D_j/\delta)$ yields the structure sequences $D$ and $S$.

\noindent\textbf{Contour and area supervision.}
The geometric loss $\Lo_{\mathrm{seq}}=\langle\ell_g(S_j,D_j;M_j^*,D_j^*)\rangle_{r_j}$ supervises the shape at every valid time, where $M^*$ is the target mask sequence and $\langle f_j\rangle_{r_j}=\sum_j r_jf_j/(\sum_j r_j+\varepsilon)$. For the global LV change, the predicted area curve $\widehat{a}_j=\sum_p S_j(p)/(A_0^*+\varepsilon)$ and the reference $a_j^*$ are normalized by the same target ED area $A_0^*$, and both values and adjacent changes are constrained:
\begin{equation}
  \Lo_{\mathrm{curve}}=\langle|\widehat{a}_j-a_j^*|\rangle_{r_j}+\lambda_\Delta\langle|\Delta\widehat{a}_j-\Delta a_j^*|\rangle_{\bar{r}_j},
  \label{eq:curve}
\end{equation}
where $\Delta a_j=a_{j+1}-a_j$ and $\bar{r}_j=r_jr_{j+1}$.

\noindent\textbf{Motion regularization.}
A low-weight monotonicity term $\Lo_{\mathrm{mono}}$ penalizes area increases before ES and decreases after ES, excluding pairs that straddle ES. A temporal smoothness term weights the mean square of the coefficient fields by $k^4$ to suppress high-order oscillations, and a spatial smoothness term penalizes their mean squared gradient. Averaged over the $K$ harmonics and weighted by $\lambda_f$, $\lambda_s$, and (for monotonicity) $\lambda_m$, they form $\Lo_{\mathrm{reg}}$. The geometry-stage objective is
\begin{equation}
\begin{aligned}
  \Lo_I={}&\Lo_{\mathrm{ref}}+\Lo_\phi+\Lo_{\mathrm{seq}}+\lambda_c\Lo_{\mathrm{curve}}\\
  &+\Lo_{\mathrm{reg}}+\beta_{\mathrm{KL}}\Lo_{\mathrm{KL}}+\lambda_i\Lo_{\mathrm{inv}}+\lambda_p\Lo_{\mathrm{pinv}},
\end{aligned}
\label{eq:geom}
\end{equation}
where the KL term is normalized by the batch size and the latent dimension, and $\beta_{\mathrm{KL}}$ is ramped up early in training. $\Lo_{\mathrm{pinv}}$ is the mean squared error between the prior means and log standard deviations from the two source inputs and, with the ED consistency, reduces the influence of the input phase. This stage updates the local encoder, $W_m$, and the reference and motion modules, with EchoCLIP and the auxiliary segmentation networks frozen; all of them are then fixed for video training.

\subsection{Structure-Guided Video Diffusion}
\label{sec:video}
Stage C (Fig.~\ref{fig:overview}C) builds on the public DynamiCrafter-256 weights~\cite{xing2024dynamicrafter} and its frozen autoencoder.

\noindent\textbf{Target appearance reference.}
Using the A4C latent as the appearance reference would carry the source-plane layout into the target, so we predict a target reference latent from $h$ and the A2C ED structure. Training mainly uses posterior trajectories; ground-truth structures are mixed in with a probability $\rho$ that decays over training, and missing contours are filled with the posterior prediction, so that the control condition adapts to predicted structures. With $S_c$ the control sequence and $D_c$ its ED structure field, the target reference head predicts $\widehat{Z}_a=H_a(h,D_c)$, which is repeated along time and concatenated channel-wise with the noisy video latent $Z_n$ at diffusion step $n$: $V_n=\Concat_c[Z_n,\RepeatOp_T(\widehat{Z}_a)]$. The ED latent of the real A2C video supervises $H_a$; at inference, $D_c=D_0$ and $S_c=S$.

\noindent\textbf{Source image context.}
The regional and global tokens are added, projected by $W_R$, and summed with $W_hh$ and the target-time projection $W_\tau\gamma(\tau_j)$ to form the per-frame context $C_{j\ell}$; the EchoCLIP feature thus enters cross-attention through the global token. $C$ keeps a fixed empty-text token, and $\tau_j$ and the noise level $n$ are encoded separately.

\noindent\textbf{Per-frame structure injection.}
A structure encoder $E_c$ extracts four-scale features $\{U^{(l)}\}_{l=1}^{4}$ from $S_c$, injected into the backbone encoder path and skip connections through zero-initialized convolutions~\cite{zhang2023adding}, $F_v^{(l)}\gets F_v^{(l)}+\ZeroConv_l(U^{(l)})$, with $F_v^{(l)}$ the backbone feature at scale $l$.

\noindent\textbf{Diffusion training.}
Each frame of the real target video $Y^*$ is replicated to three channels, normalized, and encoded into $Z_0$ by the posterior mean of the autoencoder with latent scaling. We draw $n$ uniformly from $N$ diffusion steps and mix $Z_0$ with noise $\epsilon\sim\mathcal{N}(0,I)$, weighted by $\sqrt{\bar\alpha_n}$ and $\sqrt{1-\bar\alpha_n}$, to obtain $Z_n$~\cite{ho2020denoising}. The denoiser predicts $\widehat{\epsilon}=\epsilon_\theta(V_n,n,C,\{U^{(l)}\})$ and minimizes $\Lo_{\mathrm{diff}}=\mathbb{E}_{n,\epsilon,u_q}[\Mean|\epsilon-\widehat{\epsilon}|^2]$.

\noindent\textbf{Structure and cycle constraints.}
$\Lo_a$, the mean absolute error between the predicted and real ED latents, supervises the target reference head. Images decoded from the estimated clean latent are segmented by a frozen A2C auxiliary network and compared with the stop-gradient control mask, giving the structure-following loss $\Lo_{\mathrm{follow}}$. The boundary loss $\Lo_{\mathrm{edge}}$ compares the latent change from the last frame to the first with the changes between the adjacent frames on either side, keeping the wrap-around smooth without forcing the first and last frames to be equal.

\noindent\textbf{Classifier-free guidance.}
With probability $p_{\mathrm{drop}}$ we jointly drop the source representation, the predicted reference latent, and the structure features from the denoising input, keeping the target time and the empty text; the reference prediction is still supervised. $\Lo_{\mathrm{follow}}$ and $\Lo_{\mathrm{edge}}$ apply only to low-noise samples that keep the full condition; with $b_c$ indicating a kept condition, the video objective is
\begin{equation}
\begin{aligned}
  \Lo_{\mathrm{video}}={}&\Lo_{\mathrm{diff}}+\lambda_a\Lo_a\\
  &+b_c\mathbf{1}[n\le N/2]\bigl(\lambda_g\Lo_{\mathrm{follow}}+\lambda_e\Lo_{\mathrm{edge}}\bigr).
\end{aligned}
\label{eq:video}
\end{equation}

\noindent\textbf{Optimization and inference.}
The video stage updates only the target reference head, the projections $W_R,W_h,W_\tau$, the structure branch, and the LoRA parameters~\cite{hu2022lora} of the backbone attention. Two random time positions per step are used for $\Lo_{\mathrm{follow}}$ to bound the decoding cost; the auxiliary segmentation network and the autoencoder are frozen, but gradients still propagate through them. At inference, we predict the ED reference, draw one prior sample to obtain the structure trajectory, and run 50-step DDIM sampling~\cite{song2021ddim} from independent video noise with guidance scale $w_g$, keeping the source representation, the reference latent, and the structure trajectory fixed: changing the motion sample changes the trajectory, whereas changing only the video noise changes the appearance.

\section{Experiments}
\label{sec:exp}

\subsection{Experimental Setup}
\begin{table*}[t]
  \centering
  \caption{\textbf{Quantitative comparison of cross-view generation.} The best results are in \textbf{bold} and the second best are \underline{underlined}; ED Dice and ES Dice evaluate the LV morphology at end-diastole and end-systole, respectively.}
  \label{tab:main}
  \setlength{\tabcolsep}{4.4pt}
  \begin{tabular}{llcccccccc}
    \toprule
    \multirow{2}{*}{\textbf{Method}} & \multirow{2}{*}{\textbf{Venue}} & \multicolumn{4}{c}{\textbf{EchoXFlow}} & \multicolumn{4}{c}{\textbf{CAMUS}} \\
    \cmidrule(lr){3-6}\cmidrule(lr){7-10}
    & & \textbf{FVD}$\downarrow$ & \textbf{FID}$\downarrow$ & \textbf{LPIPS}$\downarrow$ & \textbf{SSIM}$\uparrow$ & \textbf{FVD}$\downarrow$ & \textbf{LPIPS}$\downarrow$ & \textbf{ED Dice}$\uparrow$ & \textbf{ES Dice}$\uparrow$ \\
    \midrule
    DynamiCrafter-256~\cite{xing2024dynamicrafter} & ECCV 2024 & 1281.9 & 147.7 & 0.312 & 0.652 & 1672.6 & 0.353 & 0.811 & 0.757 \\
    Ultrasound-I2V~\cite{chen2024ultrasound} & MICCAI 2024 & 1232.5 & 142.1 & 0.304 & 0.660 & 1613.6 & 0.344 & 0.813 & 0.764 \\
    CogVideoX-I2V~\cite{yang2025cogvideox} & ICLR 2025 & 1158.0 & 133.8 & 0.291 & 0.670 & 1514.8 & 0.332 & 0.819 & 0.773 \\
    FramePack~\cite{zhang2025framepack} & NeurIPS 2025 & 1182.2 & 136.5 & 0.297 & 0.667 & 1556.4 & 0.337 & 0.816 & 0.769 \\
    EDG~\cite{tian2025extrapolating} & CVPR 2025 & 1076.2 & 122.6 & 0.280 & \underline{0.680} & 1418.9 & 0.320 & \underline{0.828} & \underline{0.786} \\
    ALG~\cite{choi2026alg} & CVPR 2026 & \underline{1045.7} & \underline{120.3} & \underline{0.277} & 0.678 & \underline{1398.6} & \underline{0.317} & 0.827 & 0.785 \\
    \textbf{EchoCVDiff (Ours)} & --- & \textbf{916.3} & \textbf{104.4} & \textbf{0.247} & \textbf{0.712} & \textbf{1194.4} & \textbf{0.289} & \textbf{0.857} & \textbf{0.819} \\
    \bottomrule
  \end{tabular}
\end{table*}

\begin{figure*}[t]
  \centering
  \includegraphics[width=0.97\textwidth]{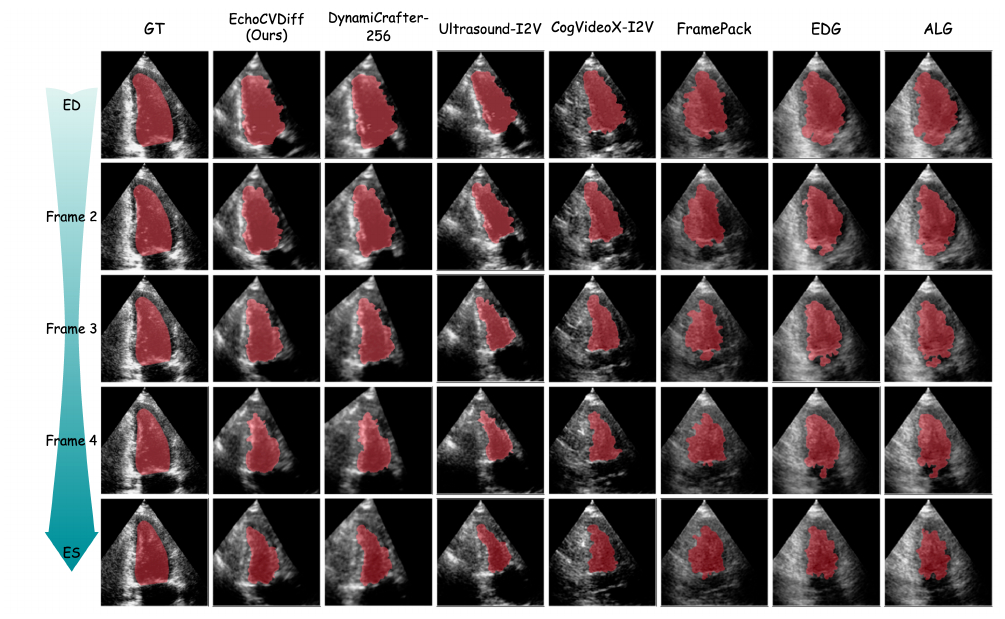}
  \caption{\textbf{Qualitative comparison of cross-view generation.} Columns: real A2C images (GT), EchoCVDiff, and the six baselines. Rows: ED, three intermediate sampled phases (Frame 2 to Frame 4), and ES; the arrow gives their temporal order. The red overlay localizes the LV region; baseline settings as in Tab.~\ref{tab:main}.}
  \label{fig:qualitative}
\end{figure*}

\noindent\textbf{Datasets.}
We use two public echo datasets. (i)~EchoXFlow~\cite{stenhede2026echoxflow} contains 666 studies from 622 patients with 35,377 recordings, of which 26,356 are single-plane 2D B-mode acquisitions. After view filtering and cycle quality control, we include 540 studies from 500 patients, forming 3,000 paired A4C--A2C samples from 6,000 videos with 7,500 complete target cycles. Patients are split into five mutually exclusive folds (0--2 for training, 3 for validation, 4 for testing), \i.e., 300/100/100 patients, 1,800/600/600 two-view pairs, and 4,500/1,500/1,500 cycles. Structural supervision preferentially uses the available clinical LV contours, with missing frames completed by an auxiliary segmentation network fitted only on the training folds. (ii)~CAMUS~\cite{leclerc2019camus} contains 500 patients; we use its 500 A4C--A2C pairs (1,000 sequences) for external generalization, evaluating image quality and ED/ES chamber morphology within the recorded phase range. Images are processed at $256\times256$, with 16 time positions uniformly selected within each complete EchoXFlow cycle. Both datasets are anonymized and public; we perform only secondary analysis.

\noindent\textbf{Evaluation metrics.}
FVD and FID~\cite{heusel2017gans} measure the distributional quality of videos and single frames. Given the content bias of FVD~\cite{ge2024content} and the multi-dimensional nature of video evaluation~\cite{huang2024vbench}, we also report LPIPS~\cite{zhang2018unreasonable}, SSIM~\cite{wang2004image}, ED/ES Dice, and the normalized area-curve error for perception, structure, and motion. An independent measurement network extracts the LV contours of the generated images, and areas are normalized by the real ED area. Paired metrics are averaged per patient and then over patients; FID and FVD use sample sets with equal patient weights.

\noindent\textbf{Implementation details.}
EchoCVDiff is implemented in PyTorch and trained on four NVIDIA GeForce RTX 4090 GPUs. The local encoder is a four-level convolutional network with 32, 64, 128, and 256 channels, the reference Transformer has two layers, four attention heads, and a hidden dimension of 256, and the ED decoder outputs a $64\times64$ distance field; the auxiliary segmentation networks of the two views are U-Nets~\cite{ronneberger2015unet}, fitted separately and then frozen. The motion latent has 32 dimensions and $K{=}4$. Both stages use AdamW~\cite{loshchilov2019adamw}. The geometry stage uses a learning rate of $10^{-4}$ for at most 50,000 updates, with the KL weight increased over the first 10,000; the video stage uses rank-16 LoRA, learning rates of $10^{-4}$ for the new branches and $5\times10^{-5}$ for LoRA, and at most 100,000 updates. Both stages use a weight decay of 0.01 and a gradient-norm limit of 1, with validation every 1,000 updates and early stopping after ten validations without improvement. The guidance scale is 3.0. All methods use training seeds 7, 17, and 27 and the same sampling seeds, and one pre-specified sample is kept for each input.

\subsection{Main Results}

\noindent\textbf{Comparison setup.}
We compare EchoCVDiff with six published methods: the general image-to-video models DynamiCrafter-256~\cite{xing2024dynamicrafter}, CogVideoX-I2V~\cite{yang2025cogvideox} (5B-I2V), and FramePack~\cite{zhang2025framepack}; the medical ultrasound method Ultrasound-I2V~\cite{chen2024ultrasound}; and the inference-time enhancement methods EDG~\cite{tian2025extrapolating} and ALG~\cite{choi2026alg} (Wan2.1-I2V implementation). All of them share a U-Net translator, fitted only on the training folds, that predicts the A2C ED image from the single A4C frame as their image-to-video input, so all patient-specific information comes from the same A4C image; text-conditioned models use a fixed A2C echo description. All methods use the same paired training data and sample-draw budget, with large backbones adapted by LoRA or adapters. Each keeps its own VAE, preprocessing, and native sampling scheme, and outputs are unified to $256\times256$ and 16 time positions.

\begin{figure*}[t]
  \centering
  \includegraphics[width=\textwidth]{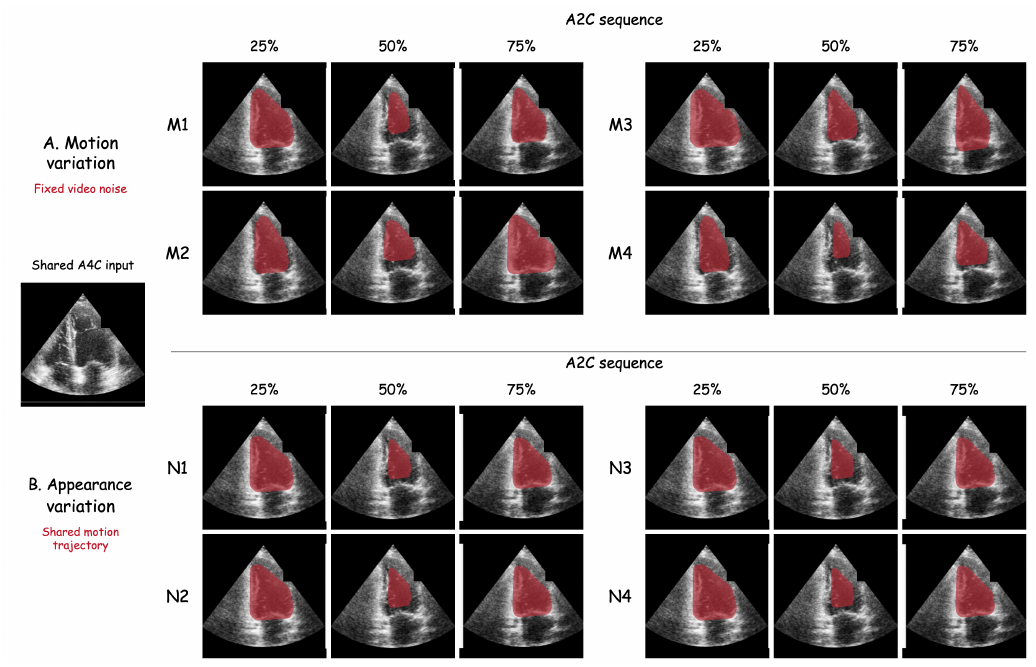}
  \caption{\textbf{Motion and appearance variation.} The shared A4C input is shown once. (A) Fixed video noise, motion samples M1--M4. (B) Fixed motion trajectory, video noises N1--N4. The three columns of each block are 25\%, 50\%, and 75\% of the cycle; red marks the annotated LV region.}
  \label{fig:variation}
\end{figure*}

\noindent\textbf{Result analysis.}
On EchoXFlow (Tab.~\ref{tab:main}), EchoCVDiff reduces FVD from 1045.7 for the best baseline, ALG, to 916.3 (12.4\%), and lowers FID and LPIPS by 13.2\% and 10.8\%, respectively; SSIM rises from 0.680 for EDG to 0.712. On CAMUS, FVD drops from 1398.6 to 1194.4 (14.6\%) and LPIPS from 0.317 to 0.289 (8.8\%), while ED and ES Dice reach 0.857 and 0.819, which are 2.9 and 3.3 percentage points higher than the best baseline, EDG. Figure~\ref{fig:qualitative} compares chamber morphology and local texture with the GT at five phases from ED to ES.

\begin{table}[t]
  \centering
  \caption{\textbf{Comparison across source input stages.} Each patient provides a single frame at each of the three stages.}
  \label{tab:stage}
  \setlength{\tabcolsep}{4pt}
  \resizebox{\linewidth}{!}{%
  \begin{tabular}{lccc}
    \toprule
    & \textbf{Full model} & \textbf{Full model} & \textbf{w/o phase fusion} \\
    \textbf{Source input stage} & \textbf{FVD}$\downarrow$ & \textbf{ED Dice}$\uparrow$ & \textbf{ED Dice}$\uparrow$ \\
    \midrule
    Near ED  & \textbf{892.8} & \textbf{0.888} & \textbf{0.886} \\
    Near ES  & 957.6 & 0.877 & 0.844 \\
    Diastole & 903.2 & 0.882 & 0.858 \\
    \bottomrule
  \end{tabular}}
\end{table}

\begin{table}[t]
  \centering
  \caption{\textbf{Ablation study of the core mechanisms.} \checkmark\ indicates that the mechanism is enabled, and `-' that it is removed.}
  \label{tab:ablation}
  \setlength{\tabcolsep}{2.4pt}
  \resizebox{\linewidth}{!}{%
  \begin{tabular}{lccccc}
    \toprule
    & \textbf{Phase} & \textbf{Stoch.} & \textbf{Struct.} & & \textbf{Curve} \\
    \textbf{Configuration} & \textbf{fusion} & \textbf{motion} & \textbf{guidance} & \textbf{FVD}$\downarrow$ & \textbf{error}$\downarrow$ \\
    \midrule
    (A) w/o phase fusion       & -          & \checkmark & \checkmark & 999.7  & 0.089 \\
    (B) w/o stochastic motion  & \checkmark & -          & \checkmark & \underline{968.6} & \underline{0.082} \\
    (C) w/o structure guidance & \checkmark & \checkmark & -          & 1143.6 & 0.110 \\
    \textbf{(D) EchoCVDiff}    & \checkmark & \checkmark & \checkmark & \textbf{916.3} & \textbf{0.072} \\
    \bottomrule
  \end{tabular}}
\end{table}

\noindent\textbf{Effect of the input stage.}
For each patient, we take single A4C frames near ED, near ES, and in diastole and fix the motion sample and the video noise. Table~\ref{tab:stage} reports the generation quality of the full model and the ED reference prediction with and without phase fusion, where the latter replaces the phase encoding and probability weighting with direct pooling of the source tokens. The ED Dice of the full model is 0.888, 0.877, and 0.882 at the three stages, a maximum difference of 0.011; phase fusion improves it by 0.2, 3.3, and 2.4 percentage points, with larger gains for non-ED inputs. Inputs near ES still give the highest FVD and the lowest ED Dice: recovering the ED shape from a single systolic frame is harder. Despite this gap, phase fusion improves ED reference prediction at all three stages. Its larger gains for non-ED inputs support phase-aware cross-view inference.

\subsection{Ablation Study}

\noindent\textbf{Effect of the core mechanisms.}
We compare four configurations on EchoXFlow (Tab.~\ref{tab:ablation}): (A) replacing the phase fusion of Sec.~\ref{sec:ref} with direct pooling of the source tokens; (B) replacing the stochastic sampling of Sec.~\ref{sec:cycle} with deterministic coefficient regression without the KL term; (C) removing the per-frame structure injection and the structure-following loss of Sec.~\ref{sec:video}; and (D) the full model. All other components, the data split, the medical encoder, the video backbone, and the training budget are shared. Removing phase fusion raises FVD from 916.3 to 999.7 and the curve error from 0.072 to 0.089. Relative to deterministic motion regression, the full model reduces the two errors by 5.4\% and 12.2\%. Removing structure guidance degrades the results most, to an FVD of 1143.6 and a curve error of 0.110, which the full model lowers by 19.9\% and 34.5\%; the per-frame structure is thus key to bridging contour motion and image synthesis.

\subsection{Motion and Appearance Analysis}

\noindent\textbf{Motion and appearance variation.}
With a shared A4C input and ED reference, Fig.~\ref{fig:variation}A fixes the video noise and varies the motion sample (M1--M4): the samples differ in chamber shape and in the magnitude of change at the same time points. Figure~\ref{fig:variation}B fixes the motion trajectory and varies the video noise (N1--N4): the chamber contours stay consistent at each time point, and the differences mainly lie in gray level and speckle texture.

\section{Conclusion}
\label{sec:conclusion}

We presented EchoCVDiff, which generates a complete A2C cardiac-cycle video from a single A4C frame at an arbitrary phase by establishing the target ED reference through phase-aware inference, sampling continuous cycle contours, and synthesizing ultrasound images with structure-guided diffusion. On EchoXFlow and CAMUS, it outperforms the compared methods in generation quality and chamber structural consistency, and it supports separate control of chamber motion and image appearance. As a single frame cannot uniquely determine the target anatomy and motion, the results reflect possible cycles compatible with the input. Future work will incorporate multi-center full-cycle data and downstream cardiac function evaluation.

\section*{LLM Usage Statement}
We used ChatGPT (OpenAI) only to polish the English, check grammar, and improve the clarity of the manuscript. The method, experiments, analysis, and conclusions are the authors' own work. The authors reviewed all language revisions and take full responsibility for the final manuscript.


\end{document}